\documentclass[11pt,a4paper]{article}
\usepackage[margin=2.5cm]{geometry}

\usepackage{cite}
\usepackage{amsmath,amssymb,amsfonts}
\usepackage{graphicx}
\usepackage{textcomp}
\usepackage{xcolor}
\usepackage{tikz}
\usetikzlibrary{arrows.meta,positioning,shapes.geometric}
\usepackage{tabularx}
\usepackage[labelfont=bf]{caption}
\usepackage{subcaption}
\usepackage[T1]{fontenc}
\usepackage{lmodern}
\usepackage{authblk}
\usepackage{lineno}

\begin{document}
\renewcommand{\figurename}{Fig.}
\title{SenZea: Decoding wearable physiological signatures of health deterioration in the elderly}

\author[1]{Petar \v{S}oli\'c\thanks{Corresponding author: petar@waveform.hr}}
\author[2]{Nevenka Dimitrova}
\author[3]{Lira Nikolovska}
\author[4]{Toni Perković}
\author[5,6,7]{Anamarija Jurčev Savičević}
\author[5]{Željka Karin}
\affil[1]{WAVEFORM j.d.o.o., Split, Croatia}
\affil[2]{Memorial Sloan Kettering Cancer Center, 1275 York Avenue, New York, NY 10065, USA}
\affil[3]{Design Computation Factory, Greater Boston, USA}
\affil[4]{Faculty of Electrical Engineering, Mechanical Engineering and Naval Architecture, University of Split, Ru{\dj}era Bo\v{s}kovi\'ca 32, 21000 Split, Croatia}
\affil[5]{Teaching Institute of Public Health of Split-Dalmatia County, Vukovarska 46, 21000 Split, Croatia}
\affil[6]{School of Medicine, University of Split, \v{S}oltanska 2A, 21000 Split, Croatia}
\affil[7]{Faculty of Health Sciences, University of Split, Ru{\dj}era Bo\v{s}kovi\'ca 35, 21000 Split, Croatia}

\date{}
\maketitle

\begin{abstract}
Health deterioration in the elderly is often accompanied by subtle changes in physiological and behavioural patterns that vary across individuals. Here we present SenZea, an AI-driven wearable monitoring platform that identifies such changes relative to individual physiological baselines. Across two monitoring campaigns involving 31 nursing-home residents with a median age of 84 years, approximately 140,000 physiological measurements were collected. Analysis revealed coordinated changes in heart rate, wrist temperature and physical activity associated with reported health deterioration. By combining personalized physiological modelling with temporal evidence accumulation, SenZea distinguishes sustained deviations, achieving an F1 score of 0.836 for healthy-state classification across four evaluated participants and 0.673 for sick classifications, respectively. SenZea integrates this approach into an operational wearable monitoring platform, enabling personalized health surveillance based on everyday physiological observations rather than population-defined thresholds or disease-specific indicators.


\end{abstract}

The rapid aging of the global population presents a significant challenge for healthcare systems and long-term care infrastructures \cite{Majumder2017}, \cite{Philip2021}. As the proportion of elderly individuals continues to increase, there is a growing need for technologies capable of supporting continuous health monitoring and early detection of physiological deterioration \cite{Damaeviius2024}, \cite{Islam2023}. Early identification of health status changes can enable timely intervention, reduce hospitalization rates, and improve quality of life for elderly individuals living independently or in assisted care environments \cite{Philip2021}, \cite{Najim2025}.

Wearable sensing technologies have emerged as a promising approach for unobtrusive and continuous monitoring of physiological signals \cite{Majumder2017}, \cite{Secara2024}. Modern wearable devices can collect multiple health-related indicators, including heart rate, skin temperature, and physical activity levels \cite{Xiang2025}, \cite{Islam2023}. When combined with Internet of Things (IoT) communication technologies, these devices enable large-scale remote monitoring systems capable of continuously collecting longitudinal health data outside traditional clinical settings \cite{Hassanalieragh2015}, \cite{Philip2021}, \cite{Wu2023}.

Despite these advances, many existing wearable monitoring systems rely on simple rule-based approaches or static threshold mechanisms \cite{Yang2023}, \cite{Vallabhuni2025}. Such approaches often fail to capture subtle physiological deviations that may precede health deterioration, particularly in elderly individuals whose physiological baselines vary significantly between subjects \cite{Damaeviius2024}, \cite{Yang2023}. Consequently, static thresholds may lead to high false alarm rates or missed early warning signals \cite{Vallabhuni2025}, \cite{Jinad2025}.

Recent advances in artificial intelligence and temporal machine learning models have opened new opportunities for detecting complex patterns in physiological time-series data \cite{Yang2023}, \cite{Damaeviius2024}. Deep learning architectures, particularly recurrent neural networks \cite{Yang2023,KishorKumarReddy2024,Gayathri2024}, are capable of learning temporal dependencies and identifying deviations from typical physiological behavior \cite{Gayathri2024}, \cite{Awais2021}. These capabilities are particularly important in elderly monitoring scenarios, where personalized baseline modeling is essential for distinguishing normal physiological variability from meaningful health anomalies \cite{Damaeviius2024}, \cite{Secara2024}.

Recent advances in wearable sensing and Internet of Things (IoT) technologies have enabled the development of continuous health monitoring systems aimed at improving elderly care and early detection of health deterioration \cite{Damaeviius2024}, \cite{Majumder2017}, \cite{Philip2021}. In the following, we review existing work in three closely related research directions: wearable monitoring systems for elderly populations, machine learning approaches for physiological anomaly detection, and IoT-based health monitoring platforms.


Wearable devices have increasingly been adopted as a means of monitoring physiological and behavioral indicators in elderly populations \cite{Majumder2017}, \cite{Secara2024}. Modern consumer devices such as Apple Watch, Fitbit, and Samsung Galaxy Watch provide continuous measurements of parameters including heart rate, activity levels, and sleep patterns \cite{piwek2016rise} \cite{Secara2024}. These devices primarily focus on wellness monitoring and fitness tracking, with limited capabilities for personalized health anomaly detection \cite{Secara2024}, \cite{Damaeviius2024}.
Research initiatives have also explored the use of wearable devices within dedicated elderly monitoring platforms \cite{Philip2021}, \cite{Najim2025}. Several European research projects, including NESTORE \cite{nesto2018}, GATEKEEPER \cite{gatekeeper2020}, and Pharaon \cite{pharaon2020}, have investigated the integration of wearable sensors within broader digital health ecosystems aimed at supporting independent living and aging-in-place strategies.
Although these systems demonstrate the feasibility of large-scale monitoring infrastructures, many rely on predefined thresholds or rule-based alert mechanisms \cite{Vallabhuni2025}, \cite{Jinad2025}. Such approaches often struggle to capture individualized physiological variability, which is particularly pronounced in elderly populations \cite{Damaeviius2024}, \cite{Philip2021}.


Machine learning approaches have shown significant potential for analyzing physiological time-series data collected from wearable sensors \cite{Yang2023}, \cite{Damaeviius2024}. Early work explored statistical anomaly detection methods and classical machine learning techniques for identifying deviations from typical physiological behavior \cite{chandola2009anomaly} \cite{Jinad2025}.
More recently, deep learning architectures have become widely adopted for modeling sequential physiological signals \cite{Yang2023}, \cite{Gayathri2024}. Recurrent neural networks, particularly Long Short-Term Memory (LSTM) architectures, have demonstrated strong performance in capturing temporal dependencies in health-related time-series data \cite{hochreiter1997lstm} \cite{Awais2021}, \cite{Gayathri2024}.
Autoencoder-based anomaly detection has also gained popularity \cite{Li2025,Alghieth2025,malhotra2016lstm} in wearable health monitoring applications \cite{Yang2023}, \cite{KishorKumarReddy2024}. These approaches learn representations of normal physiological patterns and identify anomalies based on reconstruction error \cite{malhotra2016lstm} \cite{KishorKumarReddy2024}. Variants of LSTM autoencoders have been successfully applied in health monitoring scenarios including illness prediction, cardiac anomaly detection, and behavioral monitoring from wearable devices \cite{Gayathri2024}, \cite{Awais2021}, \cite{Vallabhuni2025}.
However, most existing approaches rely on a single predictive model \cite{Vallabhuni2025}, \cite{Yang2023}. In practice, reconstruction-based anomaly detection and classification-based methods often capture different aspects of physiological behavior, suggesting that hybrid approaches may provide improved robustness \cite{Vallabhuni2025}, \cite{Jinad2025}.


The integration of wearable sensing with IoT infrastructure has enabled the development of distributed health monitoring platforms capable of collecting and analyzing physiological data at scale \cite{Hassanalieragh2015}, \cite{Philip2021}. Typical architectures consist of wearable sensing devices, communication layers, cloud-based analytics, and caregiver dashboards \cite{atzori2010internet} \cite{Hassanalieragh2015}, \cite{Wu2023}.
Several IoT-based healthcare systems have been proposed for remote patient monitoring and elderly supervision \cite{baker2017iothealth} \cite{Islam2023}, \cite{Najim2025}. These systems often rely on lightweight communication protocols such as MQTT to support large-scale device connectivity and cloud-based health analytics \cite{Islam2023}, \cite{Wu2023}.
Despite these advances, the reliability of IoT health monitoring platforms strongly depends on the accuracy of the underlying anomaly detection models \cite{Vallabhuni2025}, \cite{Yang2023}. Consequently, recent research has increasingly focused on integrating advanced machine learning techniques into IoT health monitoring pipelines \cite{Damaeviius2024}, \cite{Gayathri2024}.


Although significant progress has been made in wearable monitoring systems \cite{Majumder2017}, \cite{Philip2021}, several limitations remain. First, many platforms rely on static thresholds that do not account for personalized physiological baselines \cite{Damaeviius2024}, \cite{Secara2024}. Second, anomaly detection methods frequently rely on a single modeling approach \cite{Vallabhuni2025}, \cite{Yang2023}. Extended Data Table~\ref{tab:comparison} compares representative wearable health monitoring systems and AI approaches across dimensions such as target population, sensors, analytics methods, personalization, and IoT integration.  The comparison highlights that current platforms often lack personalized baseline modeling and hybrid AI architectures.

To address these limitations, we present \textit{SenZea}, an AI-driven wearable monitoring framework designed for detection of physiological deterioration in elderly individuals. The proposed approach focuses on learning individualized physiological baselines using multimodal wearable data and detecting deviations that may indicate potential health risks \cite{Damaeviius2024}, \cite{Xiang2025}. Unlike traditional monitoring solutions that rely on a single predictive model, SenZea introduces a hybrid anomaly detection framework that combines two complementary temporal learning strategies \cite{Vallabhuni2025}, \cite{Yang2023}.

The first component of the proposed framework is a masked Long Short-Term Memory (LSTM) autoencoder designed to learn baseline physiological behavior through reconstruction-based anomaly detection \cite{Yang2023}, \cite{Gayathri2024}. The second component is a bidirectional LSTM classifier trained to identify anomalous temporal patterns in aggregated wearable health signals \cite{Awais2021}, \cite{Vallabhuni2025}. By combining these two models through a dual-model inference strategy, the system leverages complementary model behaviors to improve anomaly detection robustness and reduce false positive alerts \cite{Vallabhuni2025}, \cite{Jinad2025}.

Although the primary contribution of this work lies in the development of AI-based anomaly detection methods for elderly health monitoring, the proposed models are integrated within a complete monitoring platform. The SenZea framework connects wearable sensing devices, cloud-based inference services, and caregiver-facing dashboards into an operational monitoring ecosystem capable of supporting real-world elderly care scenarios \cite{Hassanalieragh2015}, \cite{Philip2021}, \cite{Wu2023}.

The main contributions of this work can be summarized as follows:

\begin{itemize}

\item Development of a personalized AI framework for elderly health monitoring using multimodal wearable physiological data \cite{Damaeviius2024}, \cite{Secara2024}.

\item Proposal of a hybrid anomaly detection architecture combining a masked LSTM autoencoder and a bidirectional LSTM classifier for temporal health pattern analysis \cite{Yang2023}, \cite{Gayathri2024}.

\item Introduction of a dual-model inference strategy that exploits complementary model behavior to improve anomaly detection robustness \cite{Vallabhuni2025}, \cite{Jinad2025}.

\item Implementation and deployment of the SenZea monitoring platform as an IoT-enabled system supporting continuous elderly monitoring and caregiver decision support \cite{Hassanalieragh2015}, \cite{Philip2021}.

\end{itemize}

The novelty and significance of SenZea lie not only in integrating IoT communication, wearable sensing, and cloud analytics, but also in uniting complementary machine learning paradigms within a single framework.  By coupling a masked autoencoder with a bidirectional classifier through a dual‑model inference strategy, we advance beyond existing IoT health monitoring systems that typically rely on a single modeling paradigm.  This hybrid design enables the capture of subtle, individualized deviations in physiological patterns and provides more robust detection of deterioration events.

The Results and Methods describe the overall architecture of the SenZea platform and its four functional layers.

\section*{Results}

The monitoring campaign produced a longitudinal dataset containing physiological measurements and daily health reports collected during two monitoring waves. Table~\ref{tab:dataset_stats} summarizes the main characteristics of the dataset. The first wave included 16 participants at the Lovret nursing home and the second wave 15 participants at the DZSINO VIS nursing home, each wearing one bracelet. Of the 31 participants, 26 were women and 5 were men, and the median age was 84 years (range 59--95 years); the Lovret wave comprised 14 women and 2 men (median age 85 years, range 71--95 years) and the Vis wave 12 women and 3 men (median age 81 years, range 59--94 years). 

\begin{table}[!htbp]
\centering
\caption{Summary statistics of the SenZea dataset}
\small
\begin{tabularx}{\columnwidth}{l c}
\hline
\textbf{Dataset Property} & \textbf{Value} \\
\hline
Monitoring Wave 1 & 2022-11-25 -- 2023-04-26 \\
Monitoring Wave 2 & 2024-11-15 -- 2025-05-05 \\
Bracelets in Wave 1 & 16 \\
Bracelets in Wave 2 & 15 \\
Total sensor measurements & $\sim$140\,000 \\
Total questionnaire responses & 649 (only Wave 2) \\
Average sampling interval & $\sim$30 min \\
Sensor modalities & HR, temperature, steps \\
\hline
\end{tabularx}
\label{tab:dataset_stats}
\end{table}

To associate physiological measurements with subjective health reports, wearable sensor data were aligned with the corresponding reporting day collected by questionnaire based on timestamps. 

\subsection*{Examples of Physiological Changes}

\begin{figure}[!htbp]
\centering
\includegraphics[width=\columnwidth]{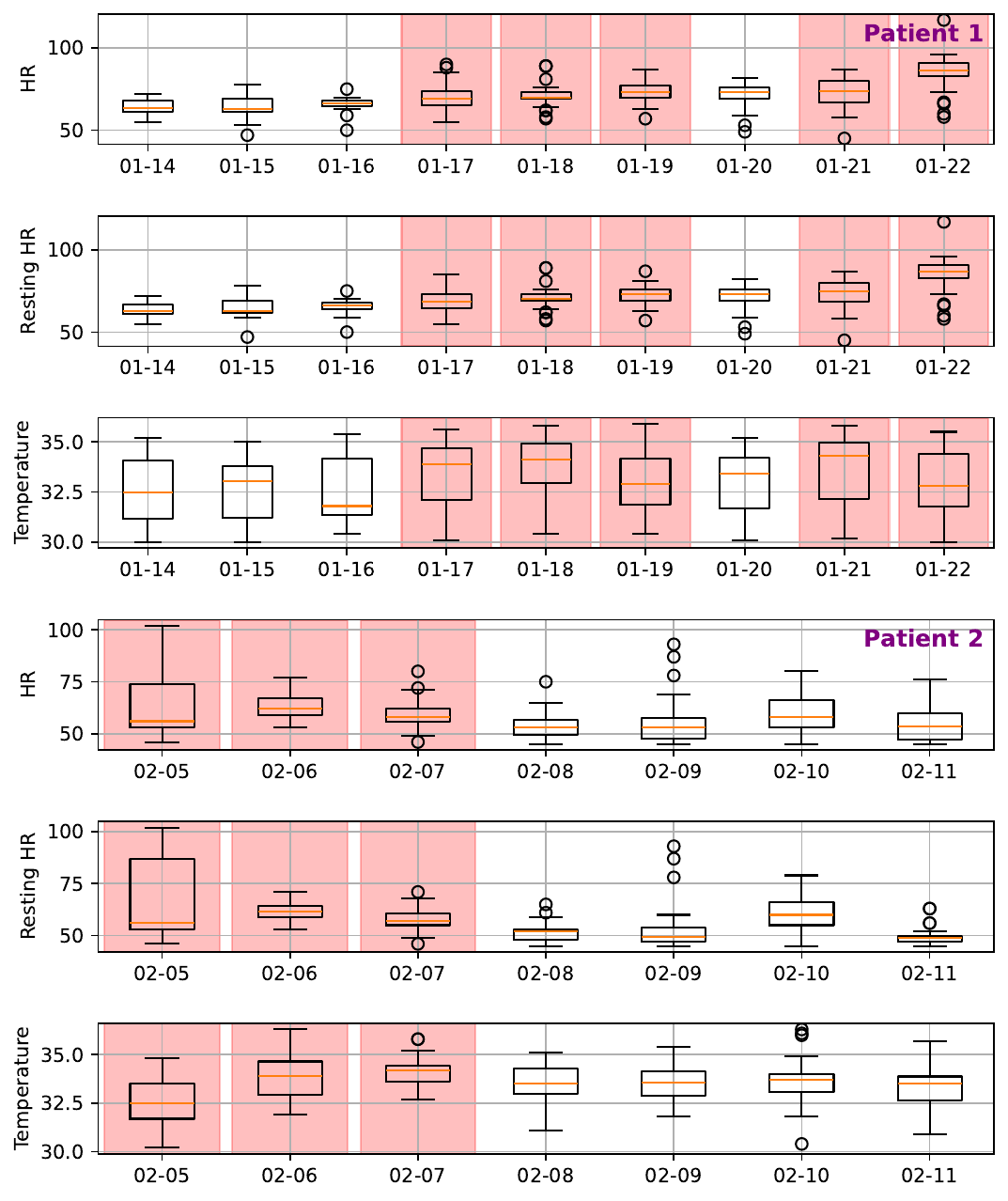}
\caption{Temporal daily boxplots of physiological signals for two representative participants. For each participant, the figure shows daily distributions of heart rate, resting heart rate estimated from low-activity intervals ($\Delta$steps $\leq 5$), and wrist temperature. Red shaded regions denote days in which health deterioration was reported through the daily questionnaire. In both participants, the reported deterioration periods are accompanied by visible shifts in heart-rate and temperature distributions relative to the preceding healthy baseline, while resting heart rate reveals changes that are less affected by movement-related activity.}
\label{fig:preliminary_examples}
\end{figure}

Figure~\ref{fig:preliminary_examples} presents two representative temporal case studies extracted from the wearable dataset. For each participant, daily boxplots are used to visualize the within-day distributions of heart rate, resting heart rate, and wrist temperature, while the red shaded regions indicate days with reported health deterioration. This representation allows the comparison of physiological behavior immediately before, during, and after the reported symptomatic period.

Several observations can be drawn from these examples. First, both participants exhibit a relatively stable physiological baseline during healthy days, followed by noticeable distributional shifts during the reported deterioration periods. In particular, heart rate distributions tend to move upward and become more dispersed, indicating altered cardiovascular dynamics during symptomatic days. Second, wrist temperature also shows a visible increase during the same periods, supporting the assumption that reported health problems are accompanied by measurable physiological changes. Third, the resting heart rate representation provides an additional view of baseline physiological state by restricting the analysis to low-activity intervals. This reduces the confounding effect of movement and reveals that the deterioration-related changes are not explained solely by increased physical activity.

Taken together, these examples indicate that deterioration events are better characterized as temporal deviations from an individual's physiological baseline than as isolated threshold violations in a single measurement. This observation directly motivates the use of personalized multivariate temporal models, since both the magnitude and the persistence of the deviations vary across participants and across sensor modalities.

These examples indicate that periods of reported deterioration are often associated with coordinated changes across multiple physiological signals, including heart rate, temperature, and activity patterns.

\subsection*{Distribution of Physiological Signals}

\begin{figure}[!htbp]
\centering
\includegraphics[width=\columnwidth]{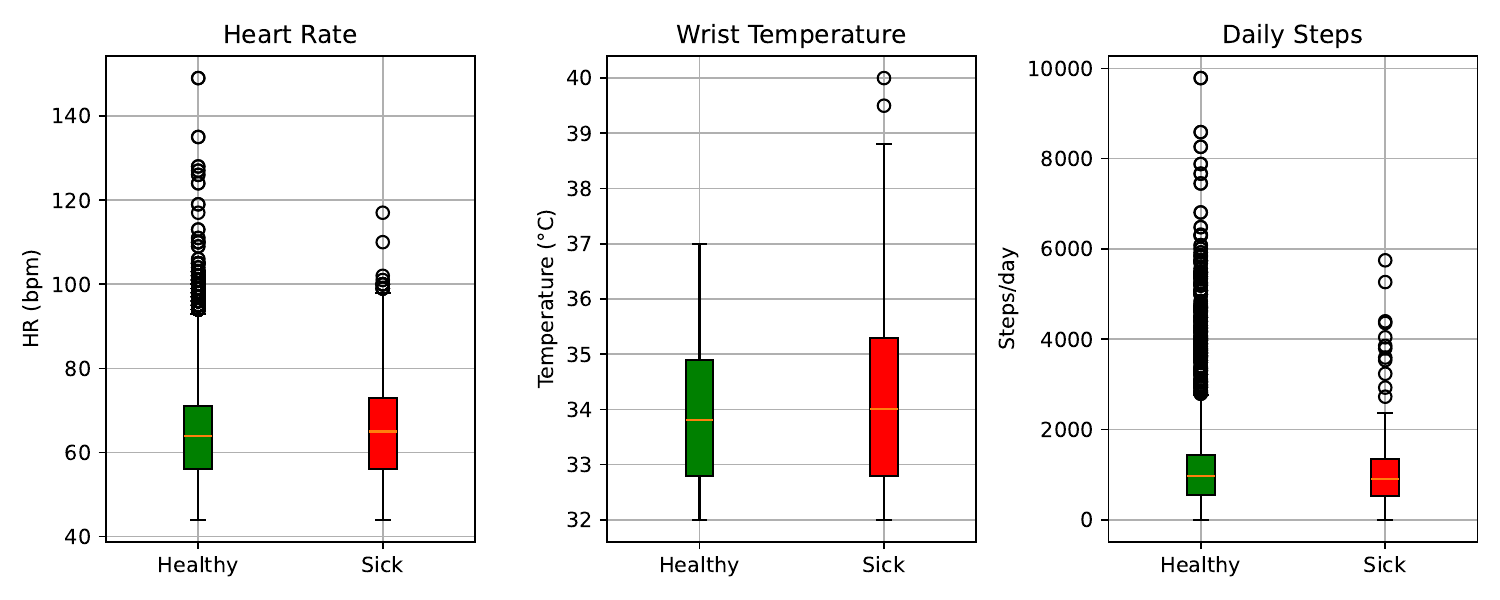}
\caption{Distribution of physiological and activity signals during healthy (green) and sick (red) monitoring periods. The figure compares heart rate, wrist temperature, and daily step counts derived from the maximum cumulative step value recorded during each day.}
\label{fig:signals_distribution}
\end{figure}

To further characterize the dataset, Fig.~\ref{fig:signals_distribution} illustrates the distributions of the three primary signals collected during monitoring: heart rate, wrist temperature, and daily physical activity. Heart rate and temperature values are derived from cleaned physiological measurements, while daily step counts are computed as the maximum cumulative step value recorded during each day.

The analysis reveals several important patterns in the collected data. Wrist temperature shows a noticeable shift toward higher values during sick monitoring periods, which is consistent with physiological responses associated with infection or inflammation. Similarly, heart rate distributions exhibit increased variability during sick periods compared to healthy days.

In contrast, daily step counts show only moderate differences between healthy and sick days, with substantial overlap between the distributions. This indicates that physical activity alone is not a reliable indicator of illness in the monitored population. Instead, activity measurements provide contextual behavioral information that complements physiological signals.

Overall, the exploratory analysis suggests that health deterioration is reflected in coordinated deviations across multiple signals rather than a single physiological indicator.  This observation motivates the use of multivariate temporal models capable of capturing complex patterns in wearable health monitoring data. Building on these insights, the Methods section introduces a hybrid anomaly detection methodology that leverages both reconstruction-based and classification-based temporal models.

\subsection*{Model Performance Comparison}

This section evaluates the proposed hybrid anomaly detection framework using the dataset collected during the SenZea monitoring campaign. The evaluation focuses on the ability of the models to detect periods associated with reported health deterioration.


Model performance was evaluated using the F1-score for both normal and deteriorating health states. In the following, the normal state is denoted as Good, while the deteriorating state is denoted as Alert.

\begin{figure}[!htbp]
\centering
\begin{subfigure}[t]{0.49\textwidth}
\raggedright\textbf{a}\par\smallskip
\centering
\includegraphics[width=\linewidth]{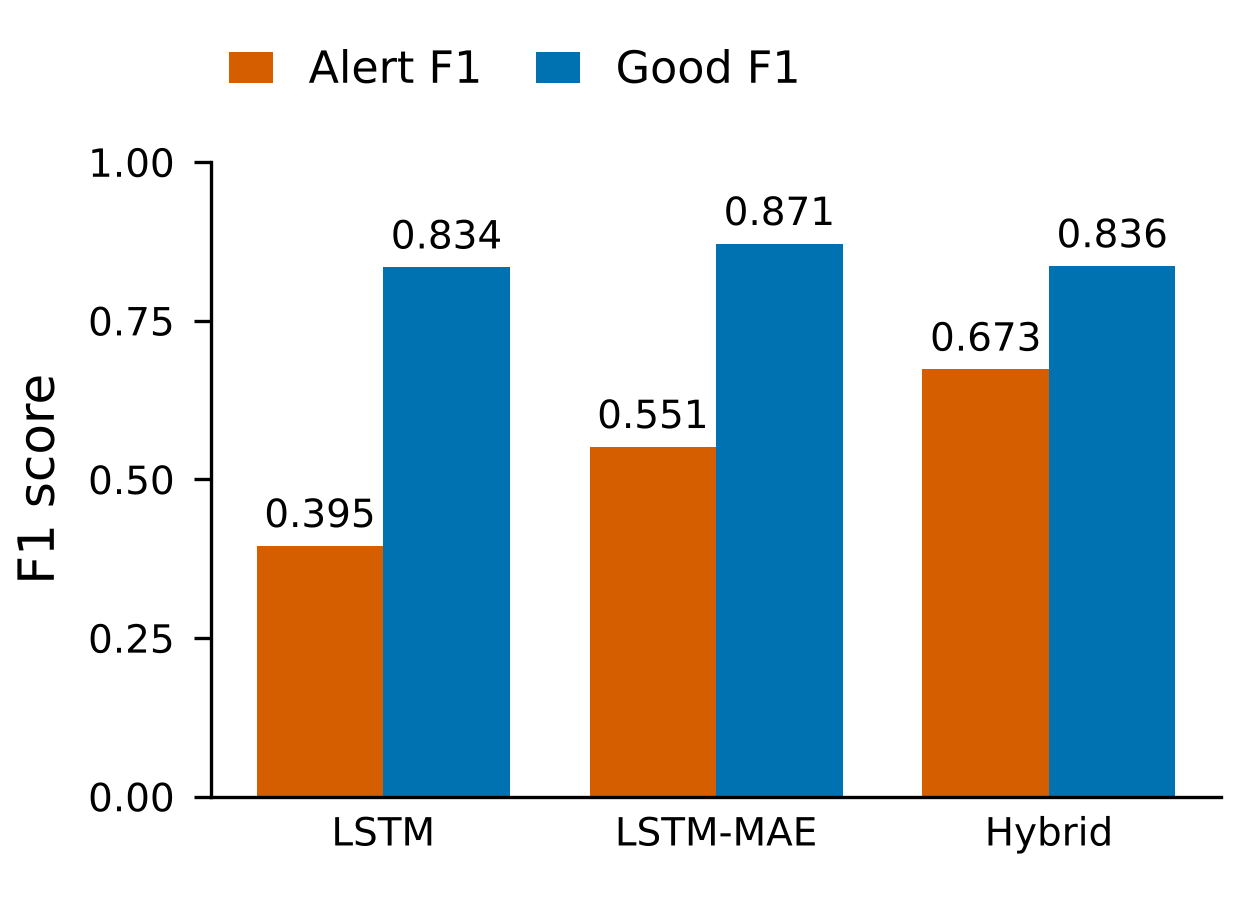}
\phantomsubcaption\label{fig:f1_comparison}
\end{subfigure}\hfill
\begin{subfigure}[t]{0.49\textwidth}
\raggedright\textbf{b}\par\smallskip
\centering
\includegraphics[width=\linewidth]{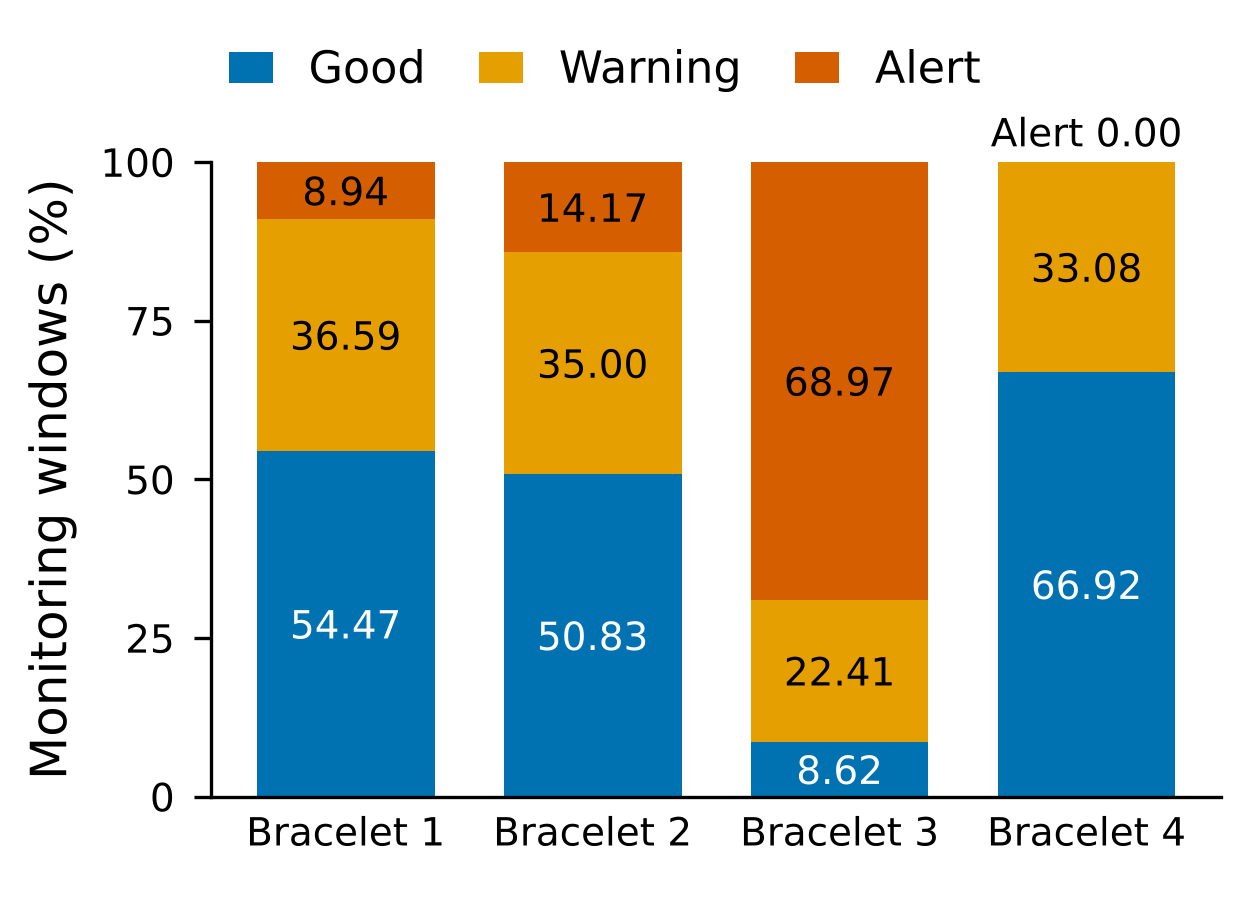}
\phantomsubcaption\label{fig:status_distribution}
\end{subfigure}
\caption{\textbf{a}, Comparison of Alert and Good F1 scores for the LSTM classifier, LSTM-MAE autoencoder, and the proposed hybrid inference model. \textbf{b}, Distribution of Good, Warning, and Alert monitoring windows across representative bracelet datasets.}
\label{fig:results_panels}
\end{figure}

Figure~\ref{fig:f1_comparison} summarizes the performance of the evaluated models. The standalone LSTM classifier achieved the lowest Alert F1 score, while the LSTM-MAE autoencoder improved the detection of deviations from baseline physiological patterns. The proposed dual hybrid model achieved the highest Alert F1 score, indicating improved sensitivity to deterioration events.

The results indicate that the hybrid inference strategy improves the detection of deterioration events compared with individual models, while maintaining competitive performance for normal monitoring periods.

In addition to model-level evaluation, the distribution of monitoring states across representative bracelet datasets was analyzed. The monitoring windows were categorized into three states: Good, Warning, and Alert.

Figure~\ref{fig:status_distribution} summarizes the distribution of monitoring states across four representative bracelet datasets. The distribution highlights the heterogeneity of the monitored participants. Some datasets are dominated by stable physiological behavior, whereas others contain extended periods of abnormal physiological patterns.

\section*{Discussion}


The experimental results show that combining reconstruction-based anomaly detection with temporal classification improves the robustness of deterioration detection in wearable monitoring data. The autoencoder captures deviations from personalized baseline physiological behavior, whereas the classifier learns temporal patterns associated with reported deterioration events. The hybrid inference strategy integrates both perspectives and therefore provides a more balanced trade-off between sensitivity to deterioration and stability during normal monitoring conditions.

One limitation of the present study is the relatively small size of the longitudinal elderly monitoring cohort, which constrains highly data-intensive architectures such as Transformers. Preliminary Transformer-based experiments improved latent separation but did not improve out-of-distribution anomaly detection performance at the current data scale. These findings suggest that recurrent architectures with stronger sequential inductive bias may outperform attention-based architectures under limited-data wearable settings. Future work will investigate self-supervised pretraining and transfer learning using public wearable datasets such as WESAD and PAMAP2 prior to personalization on elderly monitoring cohorts.


This paper presented the SenZea monitoring framework, an integrated IoT-based platform designed for continuous health monitoring of elderly individuals using wearable sensing devices and artificial intelligence models. The system combines LoRaWAN-enabled wearable bracelets, cloud-based data processing, and a hybrid machine learning framework to enable detection of potential health deterioration events.

Analysis of the collected dataset demonstrated that health deterioration is typically reflected through coordinated changes across multiple physiological signals, including heart rate, wrist temperature, and physical activity patterns. To capture these complex temporal relationships, a hybrid anomaly detection framework combining a masked LSTM autoencoder and a bidirectional LSTM classifier was proposed. The autoencoder component learns personalized baseline physiological behavior, while the temporal classifier identifies patterns associated with labeled deterioration periods. Experimental evaluation shows that the hybrid approach provides a robust mechanism for detecting deviations from individualized physiological patterns.

The SenZea system further integrates wearable sensing, IoT communication infrastructure, cloud-based analytics, and caregiver monitoring interfaces within a unified platform. This integration enables continuous monitoring, automated health-state analysis, and intuitive visualization tools that support caregivers in identifying potential health risks.

Future work will focus on extending the monitoring framework with additional physiological sensors, improving model personalization through adaptive learning strategies, and validating the system in larger-scale real-world deployments.

\section*{Methods}

This section is organized in two parts. One is related to the system that is employed to gather the data from elderly, and the second part is related to the data analysis and development of employed AI approach. 

\subsection*{SenZea Monitoring Architecture}

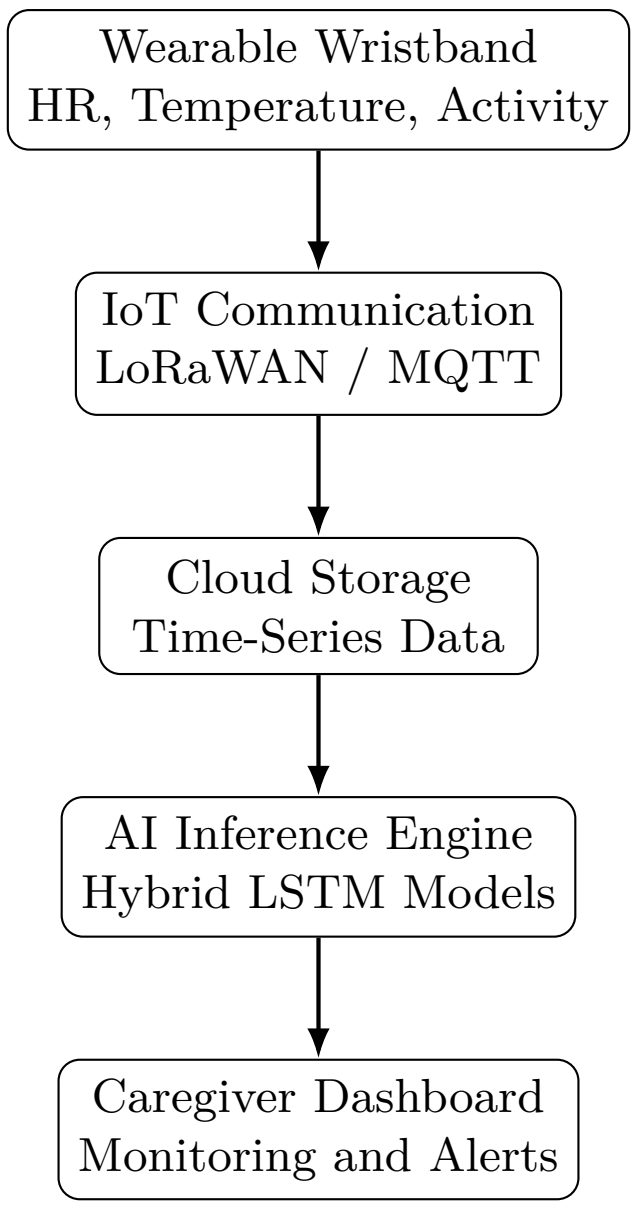
\begin{figure}[!htbp]
\centering
\begin{tikzpicture}[
    font=\footnotesize,
    node distance=0.8cm,
    box/.style={
        draw,
        rounded corners,
        align=center,
        minimum width=2.9cm,
        minimum height=0.9cm
    },
    arrow/.style={
        -{Latex[length=2mm]},
        thick
    }
]

\node[box] (wearable) {Wearable Wristband\\HR, Temperature, Activity};

\node[box, below=of wearable] (mqtt) {IoT Communication\\LoRaWAN / MQTT};

\node[box, below=of mqtt] (storage) {Cloud Storage\\Time-Series Data};

\node[box, below=of storage] (ai) {AI Inference Engine\\Hybrid LSTM Models};

\node[box, below=of ai] (dashboard) {Caregiver Dashboard\\Monitoring and Alerts};

\draw[arrow] (wearable) -- (mqtt);
\draw[arrow] (mqtt) -- (storage);
\draw[arrow] (storage) -- (ai);
\draw[arrow] (ai) -- (dashboard);

\end{tikzpicture}
\caption{Overview of the SenZea monitoring architecture. Wearable devices collect multimodal physiological data which are transmitted through the IoT communication layer to cloud storage and analyzed by the AI inference engine. Health status indicators are then presented in the caregiver monitoring dashboard.}
\label{fig:senzea_architecture}
\end{figure}

The SenZea platform is designed as an integrated wearable monitoring framework that combines multimodal physiological sensing, IoT-based data transmission, cloud-based data processing, and caregiver-oriented monitoring tools. The architecture enables continuous observation of elderly individuals while supporting the deployment of machine learning models for detection of physiological deterioration. An overview of the system architecture is illustrated in Fig.~\ref{fig:senzea_architecture}.

The platform follows a layered architecture consisting of four main functional components: wearable sensing devices, an IoT communication and ingestion layer, cloud-based data storage and processing services, and a caregiver monitoring interface.

\subsubsection*{Wearable Sensing Layer}

The sensing layer consists of wearable wristband devices designed for unobtrusive monitoring of physiological and behavioral indicators. Each device integrates multiple sensors capable of capturing heart rate, wrist temperature, and physical activity derived from step detection. Physiological measurements were collected using LoRaWAN-enabled  wristbands (GlobalSat LW360HR) designed for continuous health monitoring. The bracelets are designed for low-power operation and periodic transmission of physiological measurements, enabling long-term monitoring with minimal user interaction. Sensor measurements are automatically transmitted at regular intervals, forming continuous multivariate time-series data streams used for health-state analysis. Sensor measurements are configured for periodic transmission of every 30 minutes and aggregated into structured time-series records representing the physiological state of each monitored individual, producing a continuous multivariate time-series dataset suitable for temporal anomaly detection. The use of multimodal sensing allows the system to capture both physiological signals and activity patterns that may reflect changes in health status. In the dataset, devices were identified using color-based identifiers, which are translated here into English labels for clarity (e.g., Blue1--Blue3, Red1--Red3, Green1--Green3, Yellow1--Yellow3). This rich dataset serves as the foundation for training and evaluating the hybrid anomaly detection models.

\subsubsection*{IoT Communication, Data Ingestion and Cloud Storage}

Collected measurements are transmitted from the wearable devices through a LoRaWAN low-power wireless communication infrastructure. To support scalable device connectivity, the platform uses a lightweight messaging architecture based on the MQTT protocol. Incoming sensor messages are received by an ingestion service responsible for validating and organizing the measurements into structured time-series data. This component ensures reliable communication between wearable devices and the cloud infrastructure while enabling the monitoring system to support multiple concurrently monitored users.

Beyond range and energy efficiency, the LoRaWAN protocol used by SenZea employs adaptive data rates and AES‑128 encryption, providing secure data exchange and resilience against interference.  Gateway nodes manage network keys and session keys, ensuring that only authenticated devices can join the network and that health data remain confidential end‑to‑end.  Because LoRaWAN operates in unlicensed sub‑GHz bands, it supports cost‑effective deployments while still allowing the network to scale to hundreds or thousands of devices.  These characteristics make the communication infrastructure not only suitable for the presented elderly‑monitoring scenario but also readily transferable to other IoT healthcare applications such as chronic disease management and community‑wide health surveillance.

The underlying communication layer is built upon a LoRaWAN network topology designed for long‑range coverage and ultra‑low power consumption.  Each SenZea bracelet encrypts physiological data at the device level and transmits compact packets over secure LoRa channels to a set of gateway nodes.  The use of LoRaWAN not only maximizes battery life on the wearable devices but also incorporates built‑in network‑layer encryption, ensuring that sensitive health data remain protected during transmission.  Furthermore, the MQTT‑based ingestion service is engineered to scale to hundreds of devices without saturating network bandwidth or incurring significant latency.  Because the SenZea communication architecture follows open IoT standards, it can be readily adapted to other remote health‑monitoring use cases, highlighting its generalizability and future‑proof design.

After ingestion, sensor measurements are stored in a cloud-based data storage system that maintains historical records for each monitored participant. The cloud infrastructure also hosts the AI inference services responsible for detecting potential health anomalies. The inference pipeline periodically retrieves recent physiological measurements and prepares them for analysis by the anomaly detection models employed in this paper. Cloud-based deployment enables computationally intensive analysis while keeping the wearable devices lightweight and energy efficient.

\subsubsection*{Implementation and Caregiver Monitoring Interface}

SenZea framework is deployed and integrated into a real-world IoT infrastructure, encompassing wearable devices, communication protocols, cloud services, and caregiver-facing dashboards.  These implementation details demonstrate the feasibility of translating the proposed methodology into an operational elderly monitoring platform. The proposed SenZea framework was developed as an end-to-end monitoring platform that integrates wearable sensing, IoT communication infrastructure, cloud-based data processing, and artificial intelligence models for detection of health deterioration in elderly populations. The system architecture enables continuous physiological monitoring while providing caregivers with intuitive monitoring interfaces and automated alerting capabilities.

By integrating wearable sensing, IoT-based communication, cloud analytics, and monitoring dashboards within a unified architecture, the SenZea platform supports continuous elderly monitoring and enables identification of health deterioration. While the system architecture provides the infrastructure for large-scale data collection and monitoring, the primary scientific contribution of this work lies in the hybrid AI-based anomaly detection framework presented in the following sections.

Caregiver-oriented monitoring interface provides a centralized overview of participant health status. The dashboard visualizes physiological trends, displays anomaly alerts generated by the AI models, and enables caregivers to supervise multiple monitored individuals simultaneously. Extended Data Figure~\ref{fig:dashboard_overview} shows the resident overview used for monitoring multiple participants simultaneously. For each monitored resident, the interface lists the current status flag derived from wearable data, the bracelet battery level, the time of the last received measurement and whether the daily questionnaire entry is missing, and it highlights residents with open alerts. Notification settings and the last known location of each resident are available elsewhere in the interface.

In addition to population-level monitoring, the platform provides detailed views for individual users. Extended Data Figure~\ref{fig:dashboard_user} shows the individual interface with the open alerts of a resident and the temporal trends of step count, heart rate, wrist temperature and bracelet battery level over a selectable period. The individual view also provides the current measurements with their alert limits, the history of bracelet alerts, fall reports and the last known location of the resident.

\subsection*{Data Collection and Dataset Characterization}

This section describes the study protocol, subjective health reporting methodology, and the statistical characteristics of the dataset used for developing the proposed anomaly detection models.

\subsubsection*{Study Protocol and Data Collection}

Data collection was performed in two nursing homes in Split-Dalmatia County, Croatia: Lovret and DZSINO VIS, with the respective cohorts described in the Results section. Data were collected under an agreement between the nursing homes, the Teaching Institute of Public Health of Split-Dalmatia County and WAVEFORM j.d.o.o., which established the framework for data collection and consent in accordance with the General Data Protection Regulation (GDPR). All experimental protocols were approved by the Ethics Committee of the Teaching Institute of Public Health of Split-Dalmatia County, Split, Croatia, on 21 December 2023 (class 007-05-23-01/001, registration no. 2181-103-01-23-15). All methods were performed in accordance with the relevant guidelines and regulations, including the Declaration of Helsinki. Participation was voluntary, and written informed consent was obtained from all study participants. In both waves, participants were selected by the head nurse of the respective nursing home on the basis of their ability and willingness to cooperate and communicate, their cognitive status and their interest in the project.


\subsubsection*{Subjective Health Questionnaire}

 In parallel with bracelet data acquistion, subjective health reports were collected through a short daily questionnaire administered by a caregiver or study coordinator. These reports were used to distinguish healthy and sick monitoring periods and to construct anomaly labels for subsequent analysis.

Extended Data Table~\ref{tab:questionnaire} summarizes the daily health questionnaire used during the monitoring campaign. Each symptom category was graded using a simple ordinal scoring system indicating whether the participant experienced a deterioration relative to their usual condition. During the first wave, questionnaire was simplified, and only notes on sick days were taken, while the second wave of measurements collected systematized asnwers presented in Extended Data Table~\ref{tab:questionnaire}. A day was labeled manually as \emph{aberrant} if one or more symptom categories received a score describing health deterioration event.

\subsection*{Methodology: Hybrid Temporal Models for Personalized Health Anomaly Detection}

The exploratory analysis presented in the Results indicates that health deterioration is often reflected through coordinated deviations across multiple physiological signals rather than through a single variable. However, such deviations vary substantially across individuals and cannot be reliably detected using fixed threshold-based monitoring rules.

In time-series anomaly detection, reconstruction-based models are particularly suitable \cite{chandola2009anomaly,Li2025,KishorKumarReddy2024} when anomalous labels are sparse or incomplete, since they learn the normal dynamics of multivariate signals and identify deviations through reconstruction error \cite{chandola2009anomaly,malhotra2016lstm}. This is particularly relevant in wearable elderly monitoring, where each participant exhibits a distinct physiological baseline and only a limited number of days are explicitly labeled as sick.

Unlike conventional wearable monitoring systems that rely on population-derived thresholds, SenZea evaluates deviations relative to individualized historical baselines. Reconstruction-based models are sensitive to subtle physiological drift, whereas supervised temporal classifiers provide greater stability across transient fluctuations.

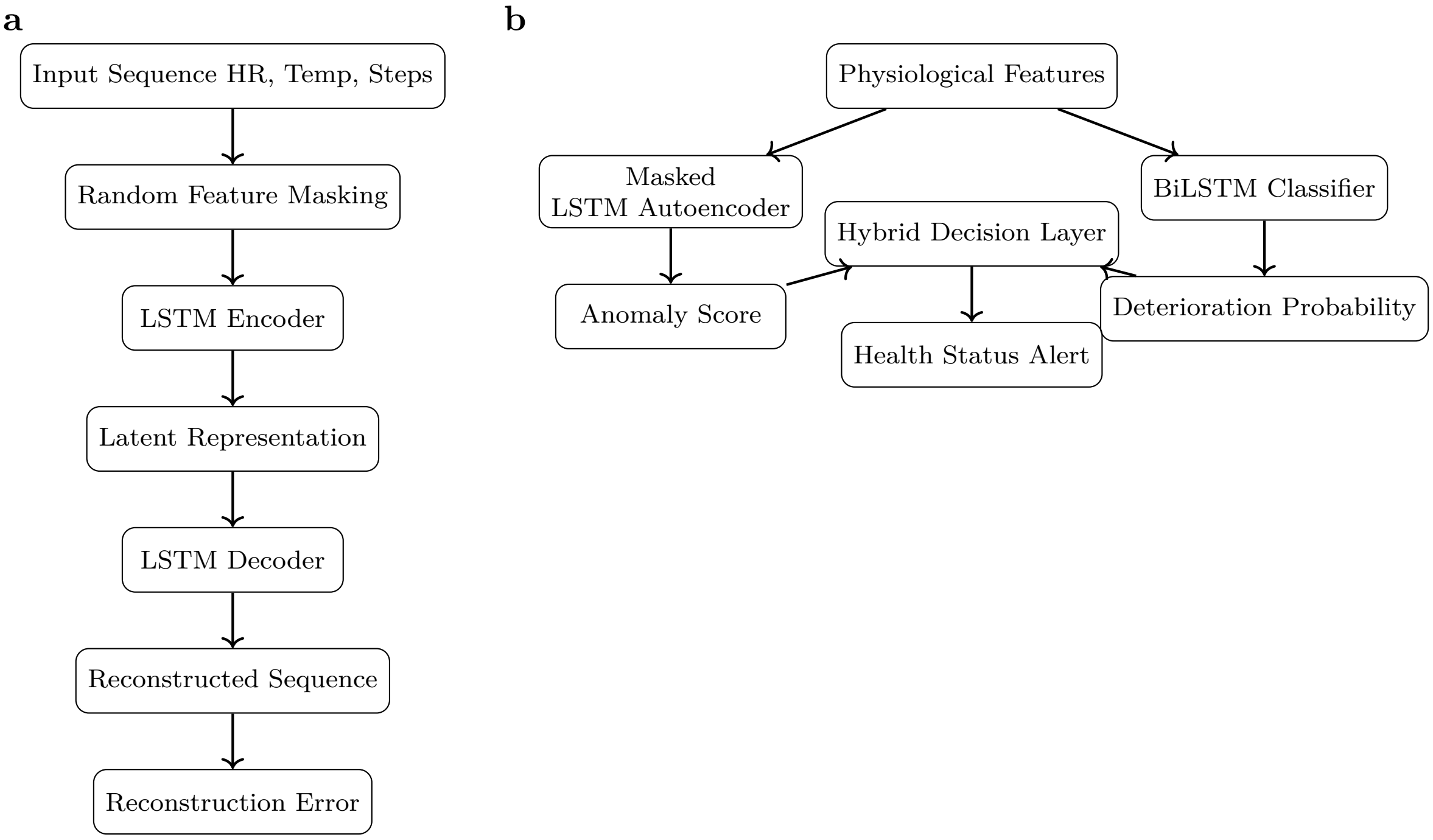
\begin{figure}[!htbp]
\centering
\renewcommand{\footnotesize}{\fontsize{8}{9.5}\selectfont}
\begin{subfigure}[t]{0.32\textwidth}
\raggedright\textbf{a}\par\smallskip
\centering
\begin{tikzpicture}[node distance=0.6cm, font=\footnotesize,
box/.style={draw, rounded corners, align=center, minimum width=2.4cm, minimum height=0.7cm},
arrow/.style={->, thick}
]

\node[box] (input) {Input Sequence HR, Temp, Steps};
\node[box, below=of input] (mask) {Random Feature Masking};
\node[box, below=of mask] (encoder) {LSTM Encoder};
\node[box, below=of encoder] (latent) {Latent Representation};
\node[box, below=of latent] (decoder) {LSTM Decoder};
\node[box, below=of decoder] (recon) {Reconstructed Sequence};
\node[box, below=of recon] (error) {Reconstruction Error};

\draw[arrow] (input) -- (mask);
\draw[arrow] (mask) -- (encoder);
\draw[arrow] (encoder) -- (latent);
\draw[arrow] (latent) -- (decoder);
\draw[arrow] (decoder) -- (recon);
\draw[arrow] (recon) -- (error);

\end{tikzpicture}
\phantomsubcaption\label{fig:autoencoder_architecture}
\end{subfigure}\hfill
\begin{subfigure}[t]{0.66\textwidth}
\raggedright\textbf{b}\par\smallskip
\centering
\begin{tikzpicture}[node distance=0.6cm, font=\footnotesize,
box/.style={draw, rounded corners, align=center, minimum width=2.5cm, minimum height=0.7cm},
arrow/.style={->, thick}
]

\node[box] (input) {Physiological Features};

\node[box, below left=0.5cm and 0.25cm of input] (ae) {Masked \\ LSTM
Autoencoder};
\node[box, below right=0.5cm and 0.25cm of input] (clf) {BiLSTM Classifier};

\node[box, below=of ae] (score) {Anomaly Score};
\node[box, below=of clf] (prob) {Deterioration Probability};

\node[box, below=1cm of input] (fusion) {Hybrid Decision Layer};
\node[box, below=of fusion] (output) {Health Status Alert};

\draw[arrow] (input) -- (ae);
\draw[arrow] (input) -- (clf);

\draw[arrow] (ae) -- (score);
\draw[arrow] (clf) -- (prob);

\draw[arrow] (score) -- (fusion);
\draw[arrow] (prob) -- (fusion);

\draw[arrow] (fusion) -- (output);

\end{tikzpicture}
\phantomsubcaption\label{fig:hybrid_inference}
\end{subfigure}
\caption{\textbf{a}, Masked LSTM autoencoder used for learning baseline physiological patterns and detecting deviations via reconstruction error. \textbf{b}, Hybrid inference framework combining reconstruction-based anomaly detection with temporal classification.}
\label{fig:model_panels}
\end{figure}

To address this challenge, we propose a hybrid anomaly detection framework combining a masked LSTM autoencoder with a bidirectional LSTM classifier. The autoencoder learns individualized physiological baselines and detects deviations from normal patterns, while the classifier learns temporal patterns associated with labeled deterioration events. The overall framework is illustrated in Fig.~\ref{fig:autoencoder_architecture} and Fig.~\ref{fig:hybrid_inference}.

Wearable measurements collected during monitoring include heart rate, wrist temperature, and physical activity derived from cumulative step counts. The devices record measurements approximately every 30 minutes, producing a multivariate physiological time series.

For modeling purposes, the signals are represented as sequences of multivariate observations containing heart rate, wrist temperature, and activity-related features derived from daily step counts. To improve training stability and reduce sensitivity to extreme values, selected physiological features are log-transformed and normalized using robust scaling.

The resulting representation forms a multivariate temporal feature space suitable for sequential modeling using recurrent neural networks.

\subsubsection*{Masked LSTM Autoencoder}

The first component of the proposed framework is a masked LSTM autoencoder designed to learn baseline physiological behavior for each monitored participant.

The model follows an encoder–decoder architecture based on stacked LSTM layers. The encoder compresses the input sequence into a latent representation capturing temporal dependencies across physiological signals, while the decoder reconstructs the original sequence from this representation.

To improve robustness and encourage the model to capture relationships between signals, a masking mechanism is applied during training. A subset of input features is randomly masked, forcing the network to reconstruct missing values from temporal context and cross-signal correlations. This strategy follows the principle of masked reconstruction used in self-supervised representation learning \cite{he2022mae}.

Anomaly detection is performed by evaluating the reconstruction error between the input sequence and the reconstructed output. Elevated reconstruction errors indicate deviations from learned baseline physiological patterns.

\subsubsection*{Bidirectional LSTM Classifier}

While the autoencoder identifies deviations from baseline behavior, it does not explicitly learn patterns associated with known deterioration events. To complement this capability, a supervised temporal classifier is introduced.

A bidirectional LSTM (BiLSTM) architecture is used to model temporal patterns associated with deteriorating health states. Bidirectional recurrent networks exploit context from both past and future observations within the sequence, which improves sequence classification performance in temporal data \cite{schuster1997brnn}.

The classifier processes sequences of physiological features and estimates the probability that a given observation window corresponds to an abnormal health state. In the proposed architecture, a convolutional preprocessing layer extracts short-term temporal patterns before the features are processed by the BiLSTM layer.


\subsubsection*{Hybrid Inference Strategy}

The outputs of the two models are combined through a hybrid inference strategy that integrates reconstruction-based anomaly detection with classification-based predictions. During inference, the autoencoder produces an anomaly score derived from the reconstruction error, while the classifier estimates the probability that the observed sequence corresponds to a deterioration event. These outputs are integrated within a confidence-weighted decision layer that combines reconstruction anomaly scores and classifier probabilities. Alerts are generated only when anomaly confidence exceeds configurable thresholds and persists across temporal windows, reducing false positives while preserving sensitivity to deterioration.


\subsubsection*{Personalized Baseline Modeling}

Physiological signals such as heart rate, temperature, and activity vary significantly across individuals, particularly in elderly populations. Instead of applying global thresholds, the proposed framework learns personalized baseline patterns using historical physiological data from each monitored participant.

By modeling individual physiological baselines, the system evaluates deviations relative to each participant’s typical behavior. This approach enables detection of subtle changes that may indicate early stages of health deterioration, even when absolute physiological values remain within population-level normal ranges.

The effectiveness of the proposed modeling framework is assessed through a series of experiments described in the Results.  The evaluation investigates the performance of the hybrid models on the SenZea dataset and compares them against standalone autoencoder and classifier baselines.

The models were trained using the available multivariate temporal dataset. Input sequences consisted of aggregated physiological features, including heart rate, wrist temperature, and activity indicators derived from step counts. For evaluation, the dataset was organized into sliding windows spanning seven consecutive days. A window was labeled as aberrant if at least one day within the window contained a reported deterioration event in the daily questionnaire. This strategy reflects the practical objective of the system, namely early detection of potential health deterioration rather than identification of isolated anomalous measurements.

The masked LSTM autoencoder was trained on second-wave data, while the bidirectional LSTM classifier was trained on first-wave data, in which each day was flagged as sick or not sick. The performance values reported in the Results were computed on the pooled seven-day windows of four bracelets, two with a typical proportion of aberrant days and two extreme cases (one with almost all days aberrant and one with a single aberrant day). Windows assigned to the Warning state were excluded from the calculation of the F1-score. 


\subsection*{Use of large language models}
ChatGPT (OpenAI) was used to improve the English language of the manuscript. The authors reviewed all content and take full responsibility for it.

\section*{Data availability}
The datasets generated and analysed during this study contain sensitive individual-level physiological measurements and health questionnaire responses collected from nursing home residents. To protect participant privacy and confidentiality, these datasets are not publicly available. Aggregate results are provided in the manuscript and its Extended Data.

\section*{Code availability}
The source code used to train and evaluate the SenZea models is not publicly available.

\section*{Funding}
This research was supported by the European Union through NextGenerationEU under Croatia's National Recovery and Resilience Plan 2021--2026 (project no.~NPOO.C3.2.R3-I1.05.0090).

\section*{Author contributions}
P.Š. and N.D. contributed to the design of the sensor fusion methods, personalized physiological baselines and temporal models, including the masked LSTM autoencoder and bidirectional LSTM classifier. T.P., N.D. and P.Š. contributed to the design of adaptive sampling and energy management for the SenZea platform. L.N., N.D., P.Š., A.J.S. and Ž.K. contributed to the design of the rules for escalating alerts to caregivers. P.Š., A.J.S. and Ž.K. coordinated the measurements in the nursing homes. P.Š., N.D. and L.N. trained and evaluated the models and wrote the first draft of the manuscript. P.Š., N.D. and T.P. revised the manuscript.

\section*{Competing interests}
WAVEFORM j.d.o.o. has filed a patent application (application no. P20261568A, pending) covering the SenZea wearable monitoring system and its method for detecting physiological deterioration. P.Š., N.D., L.N., T.P., A.J.S. and Ž.K. are named as inventors.

\bibliographystyle{IEEEtran}
\bibliography{references}

\clearpage
\section*{Extended Data}
\setcounter{figure}{0}
\setcounter{table}{0}
\renewcommand{\figurename}{Extended Data Fig.}
\renewcommand{\tablename}{Extended Data Table}

\begin{figure}[!htbp]
\centering
\includegraphics[width=\columnwidth]{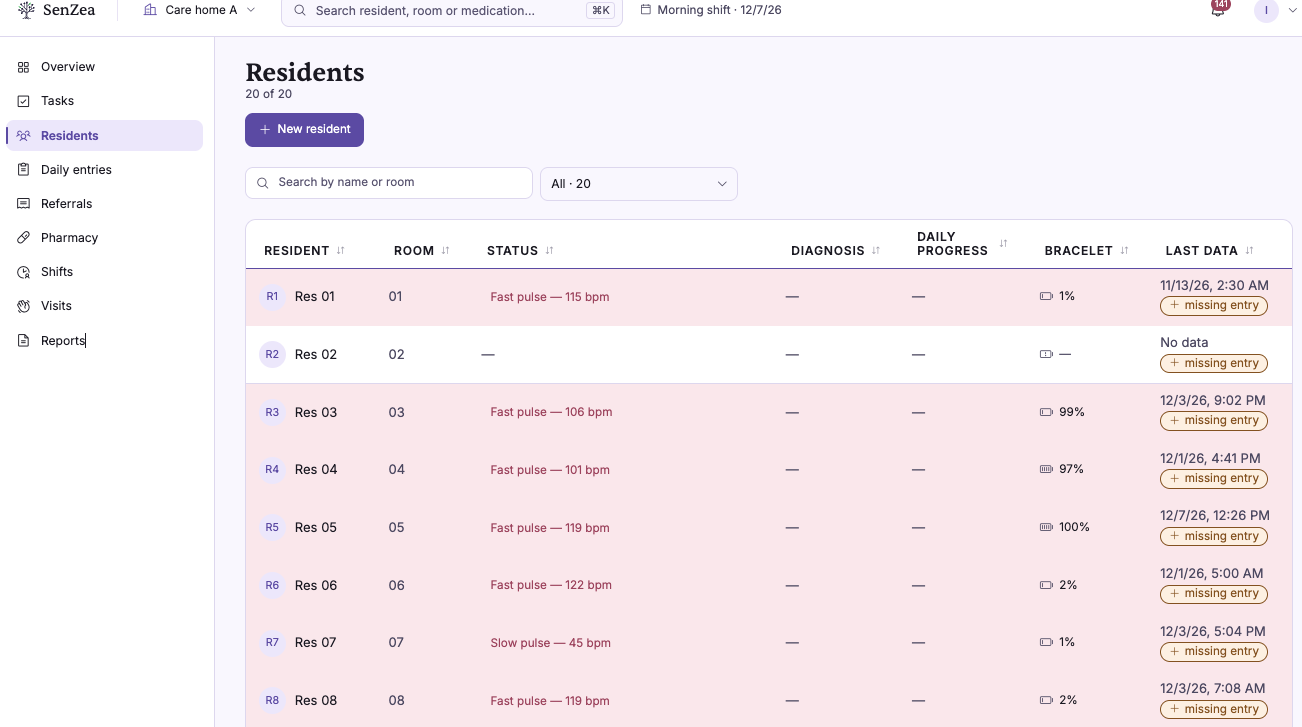}
\caption{Resident overview in the caregiver interface of the SenZea platform. For each monitored resident of a care home, the table lists the room, the current status flag raised from wearable data (for example, fast or slow pulse), the bracelet battery level, the time of the last received measurement and whether the daily questionnaire entry is missing. Rows with an open alert are highlighted, and the side menu gives access to the remaining care-home modules. Resident names, initials, room numbers and the name of the care home were replaced with pseudonyms for publication.}
\label{fig:dashboard_overview}
\end{figure}

\begin{figure}[!htbp]
\centering
\includegraphics[width=\columnwidth]{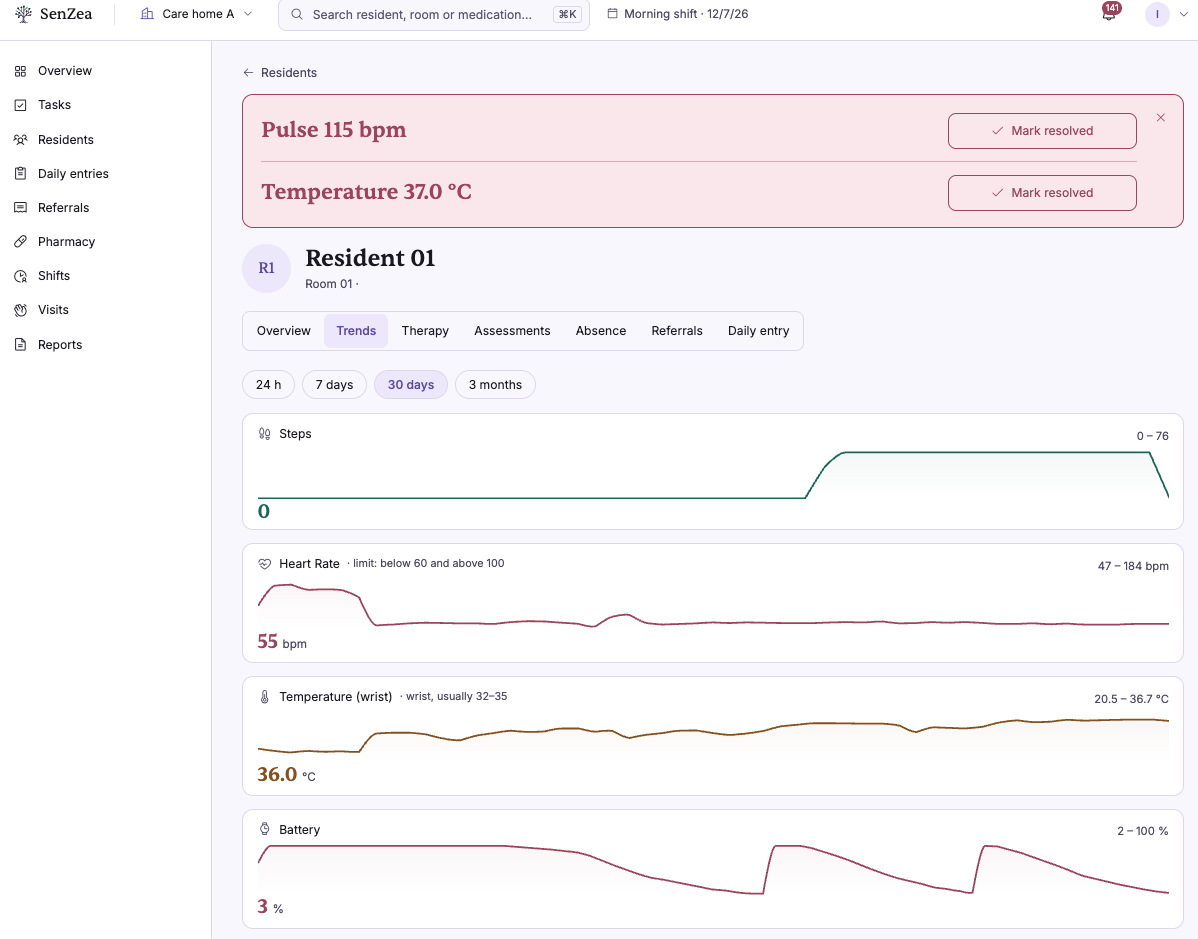}
\caption{Individual resident view in the SenZea caregiver interface (Trends tab, 30-day range). Open alerts for the resident are shown at the top and can be marked as resolved by the caregiver. The panels below show the 30-day trends of step count, heart rate with its alert limits, wrist temperature with its usual range, and bracelet battery level, each with the observed range over the selected period. The time range can be switched between 24 hours, 7 days, 30 days and 3 months. The resident name, initials, room number and the name of the care home were replaced with pseudonyms for publication.}
\label{fig:dashboard_user}
\end{figure}

\begin{table}[!htbp]
\centering
\caption{Comparison of representative wearable health monitoring systems and AI approaches}
\small
\resizebox{\textwidth}{!}{%
\begin{tabular}{p{3.2cm} p{2.5cm} p{2.8cm} p{3cm} p{2.2cm} p{2.2cm}}
\hline
\textbf{System / Study} & \textbf{Target Population} & \textbf{Sensors Used} & \textbf{AI / Analytics Method} & \textbf{Personalized Baseline} & \textbf{IoT Platform} \\
\hline

Consumer Wearables (Apple Watch, Fitbit) \cite{piwek2016rise} 
& General population 
& Heart rate, activity, sleep 
& Rule-based analytics and proprietary algorithms 
& No 
& Limited \\

NESTORE Project \cite{nesto2018} 
& Elderly individuals 
& Multimodal wearable sensors and lifestyle monitoring 
& Behavioral analytics and coaching algorithms 
& Limited 
& Yes \\

GATEKEEPER Platform \cite{gatekeeper2020} 
& Elderly and chronic patients 
& Wearables, home sensors, environmental sensors 
& Data analytics and remote monitoring 
& Limited 
& Yes \\

LSTM Autoencoder Health Monitoring \cite{malhotra2016lstm} 
& Generic physiological datasets 
& Multivariate time-series signals 
& LSTM-based autoencoder anomaly detection 
& No 
& No \\

\textbf{SenZea (Proposed)} 
& Elderly monitoring environments 
& Heart rate, wrist temperature, physical activity 
& Hybrid anomaly detection (Masked LSTM Autoencoder + Bidirectional LSTM classifier) 
& \textbf{Yes} 
& \textbf{Yes} \\

\hline
\end{tabular}
}
\label{tab:comparison}
\end{table}

\begin{table}[!htbp]
\centering
\caption{Daily health questionnaire and grading scheme}
\small
\begin{tabularx}{\columnwidth}{l X c}
\hline
\textbf{Symptom Category} & \textbf{Description} & \textbf{Score} \\
\hline
General health status & Participant feels worse compared to usual condition & 0--2 \\
Sleep quality & Sleep disturbances or poor sleep quality & 0--2 \\
Dizziness / balance issues & Episodes of dizziness or balance problems & 0--2 \\
Agitation / discomfort & Feelings of agitation or unusual discomfort & 0--2 \\
Digestive issues & Bowel or digestive problems & 0--2 \\
Inflammation / swelling & Visible swelling (e.g., legs or joints) & 0--2 \\
Fatigue / weakness & Unusual fatigue or general weakness & 0--2 \\
Other symptoms & Additional health complaints reported by participant & 0--2 \\
\hline
\end{tabularx}

\vspace{2mm}
\footnotesize{Score interpretation: 0 -- same as yesterday; 1 -- better than yesterday; 2 -- worse than yesterday.}
\label{tab:questionnaire}
\end{table}

\end{document}